%% file: main.tex
\documentclass[11pt,letterpaper]{article}

\usepackage[letterpaper,textwidth=6.85in,top=0.85in,bottom=0.9in]{geometry}
\usepackage[T1]{fontenc}
\usepackage{newtxtext}
\usepackage[numbers,sort&compress]{natbib}
\input{math_commands}

\input{preamble}

\title{\bfseries MOSAICache: Heterogeneous Memory\\for Long-Video Generation}
\author{%
  \textbf{Suyang Hou}\textsuperscript{1,*},\quad
  \textbf{Rui Zhao}\textsuperscript{2,*},\quad
  \textbf{Binyan Chen}\textsuperscript{3},\quad
  \textbf{Alex Jinpeng Wang}\textsuperscript{1,\ensuremath{\dagger}}\\[0.45em]
  \textsuperscript{1}CSU\qquad
  \textsuperscript{2}NUS\qquad
  \textsuperscript{3}USTC\\[0.45em]
  \small\textsuperscript{*}Equal contribution\qquad\textsuperscript{\ensuremath{\dagger}}Corresponding author\\[0.55em]
  \normalsize\url{https://github.com/SuyangLumiere/MOSAICache}%
}
\date{}
\hypersetup{
  pdftitle={MOSAICache: Heterogeneous Memory for Long-Video Generation},
  pdfauthor={Suyang Hou, Rui Zhao, Binyan Chen, Alex Jinpeng Wang},
  pdfsubject={Preprint}
}

\makeatletter
\let\mosaic@hyper@link@\hyper@link@
\def\mosaic@appendixdestination{separate-appendix}
\def\hyper@link@[#1]#2#3#4{%
  \edef\mosaic@destination{#3}%
  \ifx\mosaic@destination\mosaic@appendixdestination
    #4%
  \else
    \mosaic@hyper@link@[#1]{#2}{#3}{#4}%
  \fi
}
\makeatother


\begin{document}
\maketitle
\input{contents/abstract}

\begin{center}
  \begin{minipage}{\linewidth}
    \centering
    \captionsetup{hypcap=false}
    \includegraphics[width=\linewidth]{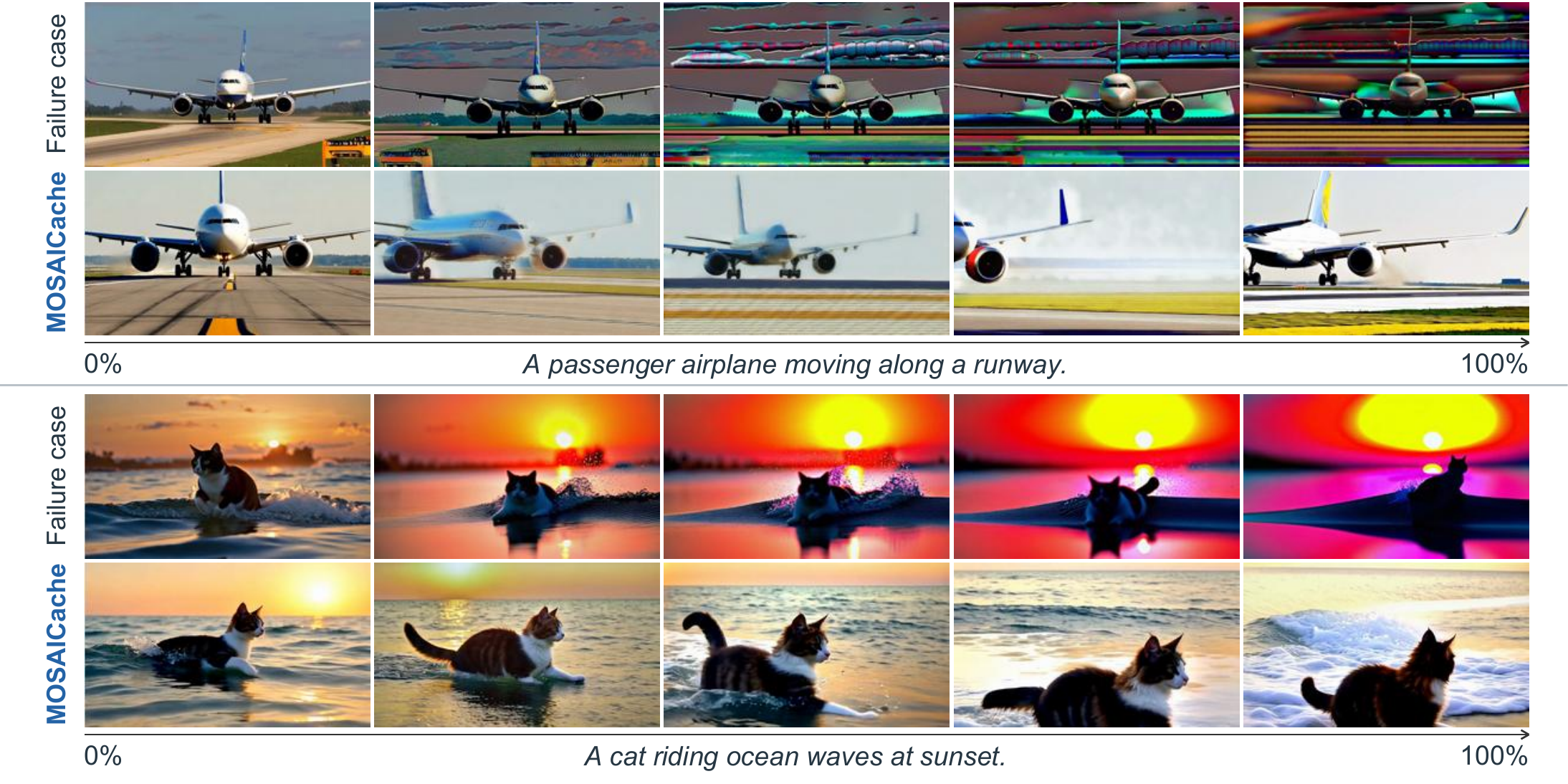}
    \captionof{figure}{\textbf{Coherent visual content over long rollouts.} Airplane and surfing-cat failure cases develop severe spatial artifacts and color drift, while \method retains coherent scene structure.}
    \label{fig:teaser}
  \end{minipage}
\end{center}

\input{contents/introduction}
\input{contents/related_work}
\input{contents/method}
\input{contents/experiments}
\FloatBarrier
\input{contents/conclusion}

{\small
\setlength{\bibsep}{2pt}
\bibliographystyle{plainnat}
\bibliography{references}
}

\end{document}

%% file: math_commands.tex
\usepackage{amsmath,amsfonts,bm}

\def\eqref#1{equation~\ref{#1}}

\def\1{\bm{1}}

\DeclareMathAlphabet{\mathsfit}{\encodingdefault}{\sfdefault}{m}{sl}
\SetMathAlphabet{\mathsfit}{bold}{\encodingdefault}{\sfdefault}{bx}{n}

%% file: preamble.tex
\usepackage{amsmath}
\usepackage{amssymb}
\usepackage{mathtools}
\usepackage{booktabs}
\usepackage{multirow}
\usepackage{tabularx}
\usepackage{array}
\usepackage{colortbl}
\usepackage{xspace}
\usepackage{xcolor}
\usepackage{microtype}
\usepackage{enumitem}
\usepackage{graphicx}
\usepackage{float}
\usepackage{algorithm}
\usepackage{algpseudocode}
\makeatletter
\providecommand{\theHALG@line}{}
\renewcommand{\theHALG@line}{\thealgorithm.\arabic{ALG@line}}
\makeatother
\usepackage{placeins}
\usepackage{needspace}
\usepackage{caption}
\usepackage{subcaption}
\usepackage{url}
\definecolor{MosaicLink}{HTML}{174C82}
\usepackage[colorlinks,allcolors=MosaicLink,pdfdisplaydoctitle]{hyperref}
\usepackage[nameinlink,capitalize,noabbrev]{cleveref}
\usepackage{tikz}
\usepackage{pgfplots}
\pgfplotsset{compat=1.18}
\usepgfplotslibrary{groupplots}
\usetikzlibrary{
  arrows.meta,
  backgrounds,
  calc,
  decorations.pathreplacing,
  fit,
  positioning,
  shapes.geometric
}

\definecolor{MosaicBlue}{HTML}{2463A6}
\definecolor{MosaicCyan}{HTML}{38A6A5}
\definecolor{MosaicGold}{HTML}{E7A52B}
\definecolor{MosaicRed}{HTML}{CB4B4B}
\definecolor{MosaicInk}{HTML}{203040}
\definecolor{MosaicGray}{HTML}{66717E}

\newcommand{\method}{\textup{\textsc{MOSAICache}}\xspace}

\newcommand{\memory}{\mathcal{M}}
\newcommand{\recent}{\mathcal{R}}

\newcommand{\ind}{\mathbb{I}}

\newtheorem{theorem}{Theorem}

\crefname{proposition}{Proposition}{Propositions}
\Crefname{proposition}{Proposition}{Propositions}
\crefname{theorem}{Theorem}{Theorems}
\Crefname{theorem}{Theorem}{Theorems}
\crefname{corollary}{Corollary}{Corollaries}
\Crefname{corollary}{Corollary}{Corollaries}

\tikzset{
  flow/.style={-Latex, line width=0.8pt, draw=MosaicInk},
  mutedflow/.style={-Latex, line width=0.65pt, draw=MosaicGray},
  module/.style={
    rounded corners=2pt,
    draw=MosaicBlue,
    fill=MosaicBlue!7,
    line width=0.8pt,
    align=center,
    inner sep=5pt
  },
  mechanism/.style={
    rounded corners=2pt,
    draw=MosaicCyan!90!black,
    fill=MosaicCyan!9,
    line width=0.9pt,
    align=center,
    inner sep=5pt
  },
  warning/.style={
    rounded corners=2pt,
    draw=MosaicRed,
    fill=MosaicRed!7,
    line width=0.8pt,
    align=center,
    inner sep=5pt
  },
  token/.style={
    minimum width=4.3mm,
    minimum height=4.3mm,
    inner sep=0pt,
    rounded corners=0.6pt
  }
}

%% file: contents/abstract.tex
\begin{abstract}
Autoregressive video generation relies on past frames to keep a scene coherent as the video grows. Under a fixed memory budget, however, retaining full-resolution history leaves room for only a few moments, while compressing every frame loses visual detail. We observe that historical frames differ in how much their spatial detail affects future generation. This motivates \method, a training-free cache policy that combines broad, low-cost historical context with sparse, full-resolution keyframes. By maintaining stable temporal coverage while reserving full spatial detail for selected keyframes, \method preserves both long-term context and fine visual structure within a fixed budget. VBench evaluations across multiple autoregressive generators show that \method better balances visual coherence and active motion than baseline cache policies, without retraining.
\end{abstract}

%% file: contents/introduction.tex
\begin{figure}[t]
  \centering
  \includegraphics[width=\textwidth]{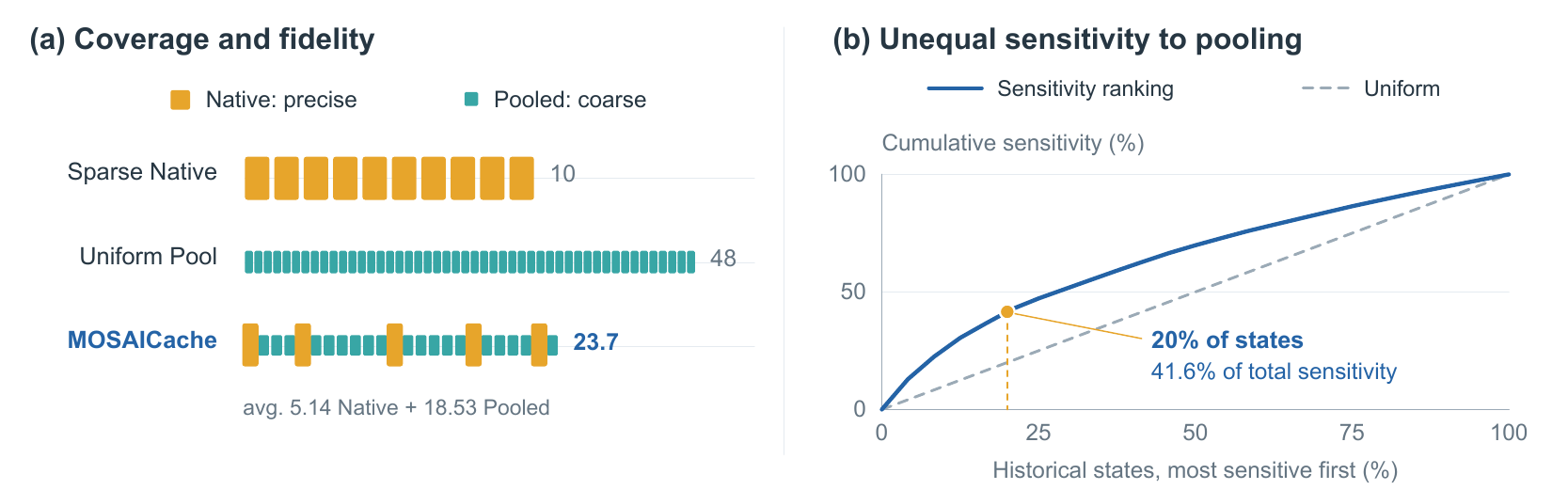}
  \caption{\textbf{Why long-video memory should be heterogeneous.} (a) Retained source chunks under a 12 frame-equivalents (FE) long-term cache cap; colors show the Native/Pooled composition. (b) Each probe replaces one Native reference with its Pooled counterpart in a paired continuation. Sensitivity is the RMS change in continuation latents divided by the Native continuation RMS. Ranking the 24 probes by this sensitivity, the top 20\% contribute 41.6\% of its sum across all probes; uniform selection contributes 20\% in expectation.}
  \label{fig:cache-observations}
\end{figure}

\section{Introduction}
\label{sec:introduction}

Autoregressive video diffusion can extend generation beyond short training clips by repeatedly conditioning on its own past~\citep{chen2024diffusionforcing,yin2025causvid,huang2025selfforcing,zhu2026causalforcing}. Sustaining a coherent, moving scene over minutes makes that past increasingly important, but an ever-growing key--value (KV) cache is incompatible with bounded inference memory. Discarding old states controls the cost while also removing scene context that later predictions may need. Long-video generation therefore requires a memory that remains informative as the rollout outgrows its capacity (\cref{fig:teaser}).

The difficulty is deciding both \emph{which moments to remember} and \emph{how precisely to remember them}. Keeping full-resolution references preserves local detail but limits the number of represented moments; pooling references increases that coverage at the cost of fine structure. Recent-window, sink, and pruning policies address different parts of this problem~\citep{xiao2023streamingllm,yi2025deepforcing,zhao2026relaxforcing,chen2026pyramidforcing,ji2026forcingkv}, yet choosing a set of retained moments does not by itself resolve this coverage--fidelity trade-off (\cref{fig:cache-observations}a). A fixed cache needs to allocate precision as well as timestamps.

Crucially, historical states differ in their sensitivity to fidelity. We probe this difference by replacing a Native reference with its low-pass Pooled counterpart and measuring the change in a paired continuation. Across the interventions, the most sensitive 20\% of probes contribute 41.6\% of the summed normalized continuation changes, compared with 20\% under uniform allocation (\cref{fig:cache-observations}b; details in \cref{app:pooling-sensitivity}). This concentration motivates a heterogeneous memory: broad compressed history supplies temporal context, while a smaller set of full-resolution references preserves detail.

We realize this design in \method. Its long-term cache combines \textbf{Pooled} references, which retain spatial low-frequency context at one quarter of the Native token cost, with sparse \textbf{Native} references that preserve the complete spatial grid. Both share one fixed token budget. This separation gives the cache a wider view of the trajectory while retaining precise visual references, without changing the generator's weights.

Heterogeneous storage leaves a second question: where should its references lie? Uniform placement maintains coverage but can miss local changes, whereas selecting the largest changes globally can cluster references into a short burst. \method reserves distributed reference slots, then refines each slot within a bounded neighborhood using second-order changes in Haar descriptors. The fidelity assigned to each slot remains fixed during this refinement. Spatial phase alignment and compact temporal indices let the frozen generator read the resulting mixed-resolution history consistently.

Our contributions are:
\begin{itemize}[leftmargin=*,nosep]
  \item We explain the distinct temporal sensitivities of low- and high-frequency history, motivating joint allocation of temporal coverage and spatial precision.
  \item We introduce \method, a training-free mixed-fidelity memory that combines broad historical context with sparse full-resolution references and coverage-aware placement.
  \item We demonstrate a better balance between visual coherence and active motion on VBench across multiple autoregressive generators, with matched-budget comparisons and rollouts up to two minutes.
\end{itemize}

\begin{figure}[t]
  \centering
  \includegraphics[width=0.96\textwidth]{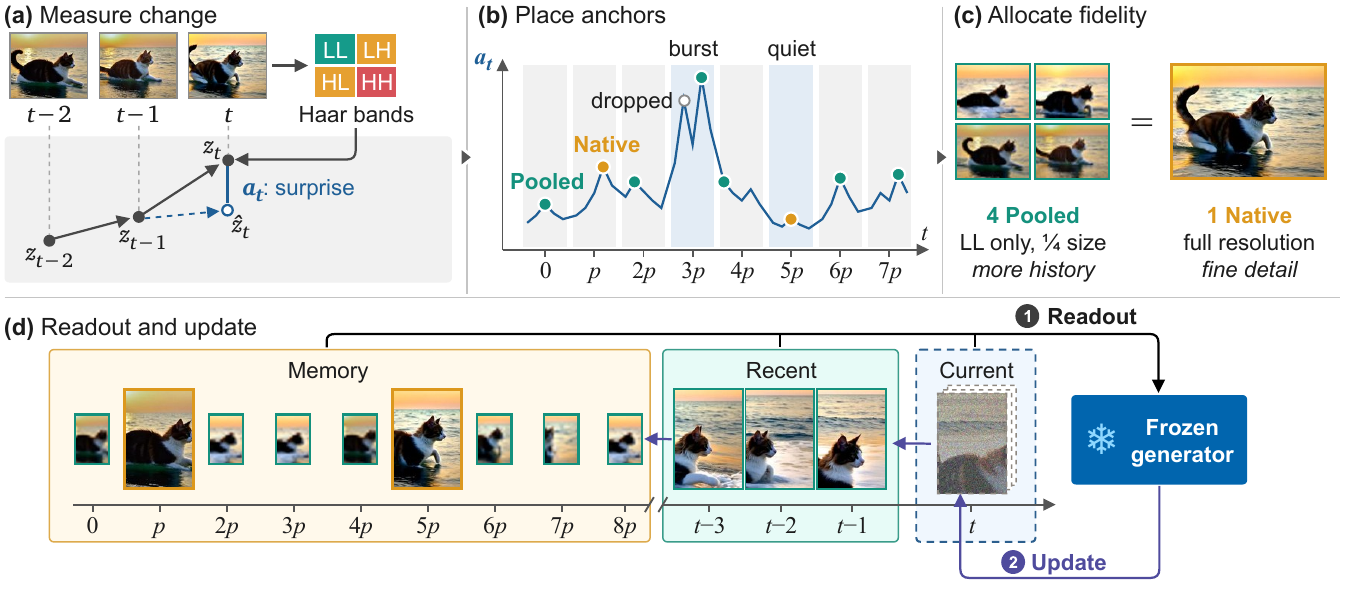}
  \caption{\textbf{Building and reading a heterogeneous video memory.} (a) Haar descriptors measure departures from local linear evolution. (b) Bounded windows refine reference timestamps while maintaining coverage. (c) Four Pooled references cost one Native reference. (d) The frozen generator reads the cache, then the completed chunk updates its history.}
  \label{fig:overview}
\end{figure}

%% file: contents/related_work.tex
\section{Related work}
\label{sec:related}

\paragraph{Autoregressive and streaming video diffusion.}
Video Diffusion Models~\citep{ho2022videodiffusion} established spatiotemporal diffusion and conditional temporal extension. StreamingT2V~\citep{henschel2025streamingt2v} extends short clips with short- and long-term conditioning, while FIFO-Diffusion~\citep{kim2024fifo} maintains a fixed denoising queue and advances it through diagonal denoising. These approaches connect bounded computation with temporal extension. Diffusion Forcing~\citep{chen2024diffusionforcing} generalizes sequence diffusion through per-token noise levels. CausVid~\citep{yin2025causvid} distills a bidirectional teacher into a causal generator, and Self Forcing~\citep{huang2025selfforcing} trains on self-generated prefixes to reduce the discrepancy between training and inference. Rolling Forcing~\citep{liu2026rolling} and Causal Forcing~\citep{zhu2026causalforcing} develop efficient rollout schedules and distillation. LongLive~\citep{yang2025longlive}, Self-Forcing++~\citep{cui2026selfforcingpp}, and MotionStream~\citep{motionstream2026} further address long-horizon training and interactive streaming. These methods establish the generator and the conditions encountered during rollout. \method operates on the resulting inference-time memory, with evaluations on both rolling and sequential schedules.

\paragraph{Allocating and compressing context.}
StreamingLLM~\citep{xiao2023streamingllm} retains attention sinks alongside recent tokens; H$_2$O~\citep{zhang2023h2o} retains heavy hitters; and SnapKV~\citep{li2024snapkv} uses an observation window to select context. PyramidKV~\citep{cai2024pyramidkv} redistributes cache capacity across layers according to their attention concentration. DivPrune~\citep{alvar2025divprune} selects diverse visual tokens, while KIVI~\citep{liu2024kivi} reduces the numerical precision of stored keys and values. These mechanisms control different dimensions of cache cost: token identity, layer allocation, redundancy, and bit width. Our Native/Pooled choice instead controls the spatial resolution of each historical reference. It assigns different token costs to precise detail and coarse scene context within a common temporal memory.

\paragraph{Memory for long-video generation.}
FramePack~\citep{zhang2025framepack} compresses input frame contexts into a bounded transformer context through a trained next-frame prediction architecture. LongDiff~\citep{li2025longdiff} combines global keyframes with local neighbors for training-free temporal extension. Among autoregressive cache policies, Deep Forcing~\citep{yi2025deepforcing} couples persistent sink references with attention-based participative compression, and Relax Forcing~\citep{zhao2026relaxforcing} relaxes redundant KV history. Pyramid Forcing~\citep{chen2026pyramidforcing}, Forcing-KV~\citep{ji2026forcingkv}, and Future Forcing~\citep{luo2026futureforcing} develop further cache organizations and selection policies. This line of work makes historical context available under bounded memory. \method treats its temporal coverage and spatial fidelity as coupled allocation decisions: distributed slots preserve historical reach, local refinement selects their timestamps, and each slot stores a Native or low-pass Pooled reference at its assigned cost.

\paragraph{Frequency structure and positional readout.}
FreeLong~\citep{lu2024freelong} and FreeLong++~\citep{lu2025freelongpp} combine global low-frequency structure with local high-frequency information. FreqForcing~\citep{li2026freqforcing} uses spectral self-anchoring to address autoregressive drift. \method uses this frequency structure to construct compact references and describe local trajectory evolution. Both resolutions enter one attention pass. Because rotary position embeddings~\citep{su2021roformer} encode position through query--key rotations, spatially pooled keys must also account for their source phases. Our readout aligns those phases before pooling and assigns compact temporal indices to the retained references, connecting heterogeneous storage to the pretrained attention interface.

%% file: contents/method.tex
\section{Method}
\label{sec:method}

\method builds a heterogeneous memory of an evolving video: Pooled references supply broad historical context, and sparse Native references preserve full spatial detail. We first define their shared budget, then describe how their timestamps follow the trajectory and how the frozen generator reads both resolutions (\cref{fig:overview}).

\subsection{Representing history at two fidelities}
\label{sec:preliminaries}
\label{sec:fidelity-allocation}

A frozen autoregressive video diffusion transformer generates chunks of $F=3$ latent frames. Each frame has $L$ spatial tokens ($L=1{,}560$ at $832\times480$). Dense Recent context $\recent_t$ supports local continuation, while long-term Memory $\memory_t$ retains references to earlier states. Their capacities are measured in dense-frame equivalents (FE):
\begin{equation}
  \begin{aligned}
    \sum_{e\in\memory_t}c(e)&\le ML,\qquad |\recent_t|_{\rm tok}\le RL,\\
    |K_t^{\rm attn}|_{\rm tok}&\le BL,
  \end{aligned}
  \label{eq:allocation-budget}
\end{equation}
where the primary configuration uses $(M,R,B)=(12,3,21)$ (canonical parameters and algorithms in \cref{tab:config,alg:token-selection,alg:history-read}).

To extend temporal reach, we reduce the spatial cost of ordinary references. A single-level 2D Haar transform separates a feature map $\mathbf X_i$ into a low-pass component and three detail bands. Let $P$ be the orthogonal projection onto the piecewise-constant $2\times2$ block subspace. Then
\begin{equation}
  \|\mathbf X_i\|_F^2
  =\|P\mathbf X_i\|_F^2+\|(I-P)\mathbf X_i\|_F^2.
  \label{eq:haar-energy}
\end{equation}
A block-average operator $\mathcal A$ stores that low-pass component using one token per block. We define
\begin{equation}
  \begin{aligned}
    e_i^{\rm nat}&=(K_i,V_i), &c(e_i^{\rm nat})&=L,\\
    e_i^{\rm pool}&=\bigl(\mathcal A_{\rm phase}(K_i),\mathcal A(V_i)\bigr),
      &c(e_i^{\rm pool})&=L/4.
  \end{aligned}
  \label{eq:native-entry}
\end{equation}
Native retains the complete spatial grid, whereas Pooled retains compact low-frequency context. Four Pooled references therefore fit in the space of one Native reference. The phase-aligned key operator $\mathcal A_{\rm phase}$ is defined in \cref{sec:memory}.

This mixed representation implements the allocation suggested by \cref{fig:cache-observations}: many historical states can contribute coarse context while a smaller set preserves full detail. Each reference slot has a predetermined Native or Pooled class. Refining the timestamp stored in a slot leaves its class and token cost unchanged, keeping the budget independent of the trajectory's activity.

\subsection{Covering history while following local evolution}
\label{sec:coverage-selection}

A useful reference set must span history and respond to changes within it. Uniform timestamps give coverage but ignore local evolution. Global Top-$K$ selection responds to large changes but can spend many references on the same short burst. We combine a temporal coverage scaffold with local reference refinement.

\paragraph{The coverage requirement.}
For a twice-differentiable representation trajectory $\mathbf h(s)$ sampled at timestamps $t_k$ with gaps $\Delta t_k=t_k-t_{k-1}$, piecewise linear interpolation obeys
\begin{equation}
  \mathcal E_{\rm approx}
  \le \frac18\max_k\left[(\Delta t_k)^2
    \sup_{s\in[t_{k-1},t_k]}\|\ddot{\mathbf h}(s)\|_2\right].
  \label{eq:trajectory-bound}
\end{equation}
The bound couples gap size with local curvature: coverage controls the former, and refinement responds to the latter.

\begin{figure}[t]
  \centering
  \includegraphics[width=\textwidth]{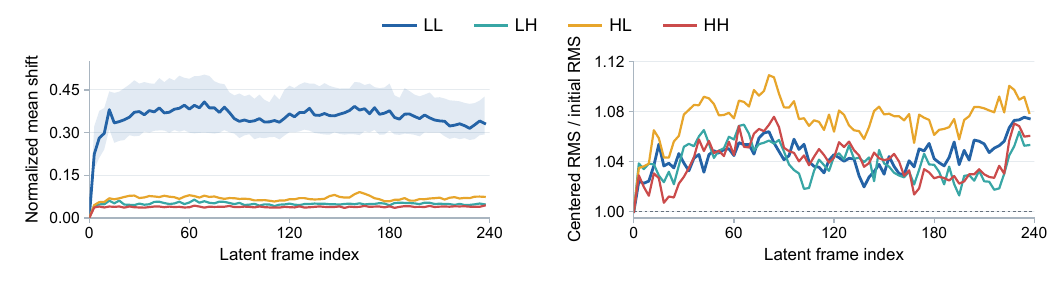}
  \caption{\textbf{Haar-band evolution motivates multiscale trajectory descriptors.} Left: median normalized subband mean shifts, with the $\mathrm{LL}$ interquartile range shaded. Right: median centered RMS relative to its initial value. The measured trajectories show distinct offset and scale evolution, motivating both types of coordinates in $\mathbf z_t$.}
  \label{fig:spectral-evolution}
\end{figure}

\paragraph{Measuring local evolution.}
The measured Haar trajectories in \cref{fig:spectral-evolution} show that band means and scales evolve differently. We track both types of change in a 13-D descriptor $\mathbf z_t$ computed from layer-0 clean values of each finalized chunk: four relative log-band scales, one global log-scale, four within-chunk frame differences, and four signed band biases (definitions in \cref{app:descriptor-score}). These statistics reuse the completed forward pass.

First-order differences remain large during smooth constant-velocity evolution. We instead predict the next descriptor by local linear extrapolation and score its residual:
\begin{equation}
  \hat{\mathbf z}_t=2\mathbf z_{t-1}-\mathbf z_{t-2},\qquad
  a_t=\|\mathbf z_t-\hat{\mathbf z}_t\|_2.
  \label{eq:evolution-innovation}
\end{equation}
This second-order innovation provides a causal, inexpensive signal for refining reference timestamps.

\paragraph{Refining distributed slots.}
Nominal anchors $\bar t_k=kp$, spaced by $p$, reserve slots across the trajectory. Each anchor has a non-overlapping candidate window $\mathcal N_k=[kp-\delta,kp+\delta]\cap\mathbb Z$, with $0\le2\delta<p$. Its reference is the local winner:
\begin{equation}
  t_k^\star=\arg\max_{t\in\mathcal N_k}a_t,\qquad
  p-2\delta\le t_k^\star-t_{k-1}^\star\le p+2\delta.
  \label{eq:coverage-selection}
\end{equation}
Thus a burst can move the reference within its neighborhood while the other slots continue to represent the rest of history. The slot's preset fidelity determines whether its winner is stored as Native or Pooled. Online, an arriving chunk compares its score with the incumbent of at most one slot, requiring $O(1)$ work per update and $O(T)$ selection work over $T$ chunks.

\subsection{Reading mixed resolutions consistently}
\label{sec:memory}

The frozen transformer must read Native and Pooled keys on different spatial grids. Directly averaging position-encoded keys mixes their 3D-RoPE phases. For a $2\times2$ block $\mathcal B$ with representative coordinate $p_0$ and spatial RoPE rotation $\mathbf R_p$, we store
\begin{equation}
  \mathbf k_{\rm pool}=\mathbf R_{p_0}^{-1}
    \left(\frac14\sum_{p\in\mathcal B}\mathbf R_p\mathbf k_p\right),\qquad
  \mathbf v_{\rm pool}=\frac14\sum_{p\in\mathcal B}\mathbf v_p.
  \label{eq:phase-aligned-pooling-main}
\end{equation}
At readout, the standard rotation $\mathbf R_{p_0}$ recovers the average rotated source key. For any rotated query $\tilde{\mathbf q}$,
\begin{equation}
  \langle\tilde{\mathbf q},\mathbf R_{p_0}\mathbf k_{\rm pool}\rangle
  =\frac14\sum_{p\in\mathcal B}
    \langle\tilde{\mathbf q},\mathbf R_p\mathbf k_p\rangle.
  \label{eq:rope-inner-product-main}
\end{equation}
This identity preserves the mean source-key logit before softmax. Retained entries are sorted by source timestamp and assigned compact consecutive temporal indices immediately preceding $\recent_t$. The generator then reads the combined cache in one attention pass (\cref{fig:overview}d); implementation details appear in \cref{app:rope-memory,app:cache-algorithms}.

\subsection{Connecting memory design to conditioning error}
\label{sec:drift-theory}

Synthesizing our dual-fidelity storage, bounded-gap selection, and phase-aligned readout, we bound the conditioning discrepancy between full-history attention and bounded-memory attention via three orthogonal error sources (proof in \cref{app:drift-proof}):
\begin{theorem}[Three-Term Drift Bound]
\label{thm:drift-bound-main}
For any bounded-memory policy $\memory_t = \memory_t^{\mathrm{ord}} \cup \{e_{t_k^\star}\}_{k\in\mathcal{K}_{\mathrm{turn}}}$ operating under \cref{eq:allocation-budget}, the expected conditioning discrepancy $\mathcal{E}_{\mathrm{drift}}(\memory_t)$ satisfies
\begin{equation}
  \begin{aligned}
    \mathcal{E}_{\mathrm{drift}}(\memory_t)
      &\le \underbrace{C_1 \max_{k} (\Delta t_k)^2 \|\ddot{\mathbf{h}}_{\mathrm{LL}}\|_\infty}_{\mathcal{E}_{\mathrm{cover}}:\text{ Temporal Gap Drift}}\\
      &\quad + \underbrace{C_2 \sum_{e\in\memory_t^{\mathrm{ord}}} \sigma_{\mathrm{HF}}^2(e)\|\Delta\phi_{\mathrm{HF}}(e)\|_2^2}_{\mathcal{E}_{\mathrm{alias}}:\text{ High-Freq.\ Aliasing Drift}}\\
      &\quad + \underbrace{C_3 \sum_{k\in\mathcal{K}_{\mathrm{turn}}} \ind[f_k=\mathrm{Pool}]\,\|(I-P)\mathbf{X}_{t_k^\star}\|_F^2}_{\mathcal{E}_{\mathrm{detail}}:\text{ Keyframe Detail Truncation}}.
  \end{aligned}
  \label{eq:drift-decomposition}
\end{equation}
\end{theorem}
\Cref{thm:drift-bound-main} explains why single-axis policies fail under fixed budgets: Recent FIFO suffers from $\mathcal{E}_{\mathrm{cover}}$ explosion, Sparse Native suffers from $\mathcal{E}_{\mathrm{cover}} + \mathcal{E}_{\mathrm{alias}}$ across wide gaps, and Uniform Pooling suffers from $\mathcal{E}_{\mathrm{detail}}$ at turning points. \method jointly suppresses all three terms via broad Pooled $\mathrm{LL}$ coverage and sparse curvature-anchored Native keyframes (\cref{sec:exp-fixed-budget,sec:exp-selector}).

%% file: contents/experiments.tex
\section{Experiments}
\label{sec:experiments}

\begin{figure}[!tbp]
  \centering
  \includegraphics[width=0.90\textwidth]{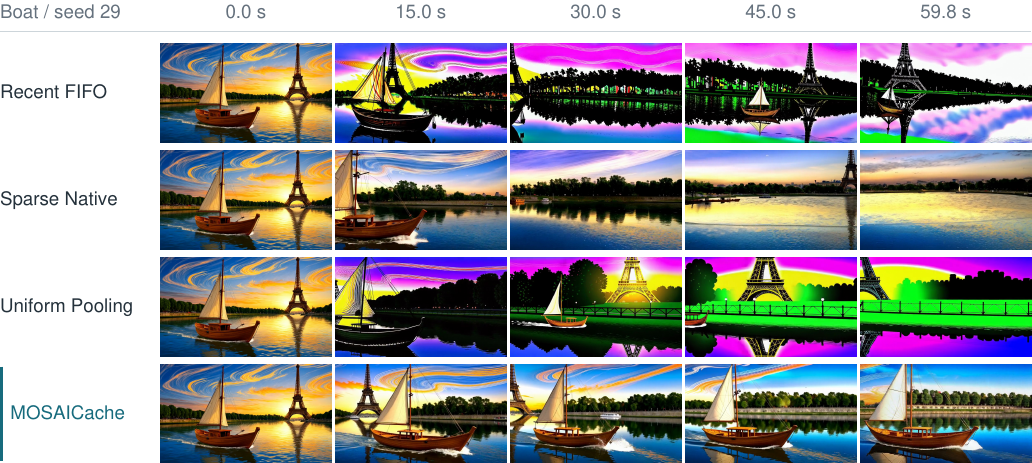}
  \caption{\textbf{Fixed-budget qualitative comparison.} Five shared timestamps from 0.0 to 59.8 seconds with the same prompt, seed, checkpoint, generation schedule, and 15-FE physical cache. Recent FIFO and Uniform Pooling develop strong color shifts; \method retains the boat and painted scene at the sampled times.}
  \label{fig:exp-qualitative}
\end{figure}

\begin{table}[!tbp]
  \centering
  \caption{\textbf{VBench-Long comparison at 30 and 60 seconds.} TF denotes training-free inference and FPS denotes throughput. Bold and underlined values indicate the best and second-best results within each horizon.}
  \label{tab:exp-vbench-long}
  \footnotesize
  \setlength{\tabcolsep}{3pt}
  \renewcommand{\arraystretch}{1.04}
  \resizebox{\textwidth}{!}{%
  \begin{tabular}{@{}llccrrrrrrr@{}}
    \toprule
    Horizon & Method & TF & FPS $\uparrow$ & Subject $\uparrow$ & Background $\uparrow$ & Aesthetic $\uparrow$ & Imaging $\uparrow$
      & Motion $\uparrow$ & Dynamic $\uparrow$ & Average $\uparrow$ \\
    \midrule
    \multirow{9}{*}{30 s}
      & CausVid~\citep{yin2025causvid}                           & $\times$     & 15.78 & 97.92 & 96.77 & 59.77 & 66.36 & 98.08 & 47.21 & 77.69 \\
      & Self Forcing~\citep{huang2025selfforcing}                & $\times$     & 15.75 & 97.34 & 96.47 & 59.44 & 68.58 & 98.63 & 36.62 & 76.18 \\
      & Rolling Forcing~\citep{liu2026rolling}            & $\times$     & 15.82 & \textbf{98.07} & \textbf{96.84} & 60.75 & \textbf{70.73} & \underline{98.74} & 32.71 & 76.31 \\
      & LongLive~\citep{yang2025longlive}                        & $\times$     & \textbf{18.16} & \underline{97.97} & \underline{96.83} & 61.51 & 69.07 & \textbf{98.76} & 45.55 & 78.28 \\
      & Deep Forcing~\citep{yi2025deepforcing}                   & \checkmark   & 15.79 & 97.34 & 96.48 & 60.68 & \underline{69.31} & 98.27 & 57.56 & 79.94 \\
      & FreqForcing~\citep{li2026freqforcing}                    & \checkmark   & 13.52 & 97.42 & 96.51 & \underline{61.64} & 68.92 & 98.65 & 58.40 & 80.26 \\
      & CausVid + Relaxed KV~\citep{zhao2026relaxforcing}        & \checkmark   & 16.41 & 97.87 & 96.71 & 59.87 & 67.17 & 97.58 & 59.88 & 79.85 \\
      & Relax Forcing~\citep{zhao2026relaxforcing}               & \checkmark   & 16.33 & 96.99 & 96.12 & 60.13 & 68.50 & 97.80 & \underline{65.67} & \underline{80.87} \\
      & \textbf{\method\ (Ours)}                                 & \checkmark & \underline{16.58} & 96.64 & 95.77 & \textbf{63.07} & 66.96
                                                                 & 97.81 & \textbf{88.33} & \textbf{84.76} \\
    \midrule
    \multirow{9}{*}{60 s}
      & CausVid~\citep{yin2025causvid}                           & $\times$     & 15.78 & 97.81 & 96.75 & 59.42 & 65.84 & 98.09 & 46.44 & 77.39 \\
      & Self Forcing~\citep{huang2025selfforcing}                & $\times$     & 15.75 & 96.31 & \textbf{96.82} & 56.45 & 66.33 & 98.21 & 31.98 & 74.35 \\
      & Rolling Forcing~\citep{liu2026rolling}            & $\times$     & 15.82 & \textbf{97.94} & \underline{96.76} & 60.02 & \textbf{70.72} & \underline{98.71} & 32.50 & 76.11 \\
      & LongLive~\citep{yang2025longlive}                        & $\times$     & \textbf{18.16} & \underline{97.85} & 96.74 & \underline{61.29} & 69.11 & \textbf{98.75} & 43.49 & 77.87 \\
      & Deep Forcing~\citep{yi2025deepforcing}                   & \checkmark   & 15.79 & 96.96 & 96.32 & 59.86 & \underline{69.27} & 98.23 & 57.19 & 79.64 \\
      & FreqForcing~\citep{li2026freqforcing}                    & \checkmark   & 13.48 & 97.18 & 96.38 & 61.12 & 68.84 & 98.54 & 57.95 & 80.00 \\
      & CausVid + Relaxed KV~\citep{zhao2026relaxforcing}        & \checkmark   & 16.41 & 97.70 & 96.62 & 59.27 & 66.49 & 97.53 & 57.78 & 79.23 \\
      & Relax Forcing~\citep{zhao2026relaxforcing}               & \checkmark   & 16.33 & 96.81 & 95.97 & 59.58 & 68.66 & 97.74 & \underline{66.49} & \underline{80.88} \\
      & \textbf{\method\ (Ours)}                                 & \checkmark & \underline{16.58} & 96.51 & 95.72 & \textbf{62.48} & 66.75
                                                                 & 97.92 & \textbf{88.40} & \textbf{84.63} \\
    \bottomrule
  \end{tabular}}
\end{table}

\subsection{Experimental setup}
\label{sec:exp-setup}

We evaluate a frozen Wan2.1-T2V-1.3B Causal-Forcing checkpoint~\citep{wanteam2025wan,zhu2026causalforcing} at $832\times480$ resolution with three latent frames per chunk, four denoising steps, and 16 decoded frames per second. The main benchmark uses 48 prompts and three paired seeds (17, 29, 43), with 30-second videos taken as exact prefixes of 60-second rollouts. Following VBench-Long~\citep{huang2024vbenchpp}, we report six dimensions on a 0--100 scale and their Average, together with throughput and trajectory drift diagnostics. Paired confidence intervals use 10,000 prompt-level bootstrap resamples.

The controlled cache comparisons hold the checkpoint, generation schedule, 15-FE physical cache (M12/R3), and 21-FE attention cap fixed. Two-minute scaling uses a 12-prompt subset with three seeds on rolling Causal-Forcing (M12/R3) and sequential Self-Forcing (M4/R3), under the same 21-FE attention cap. Throughput and runtime profiling use an H100 GPU. Further configuration details appear in \cref{app:schedule-short,app:cache-algorithms}.

\subsection{Quality and motion across autoregressive systems}
\label{sec:exp-main}

\Cref{tab:exp-vbench-long} includes training-based generators~\citep{yin2025causvid,huang2025selfforcing,liu2026rolling,yang2025longlive} and training-free cache or frequency policies~\citep{yi2025deepforcing,li2026freqforcing,zhao2026relaxforcing}. \method achieves the highest reported Average at both 30 seconds (84.76) and 60 seconds (84.63). At 60 seconds, its lead is 3.75 points over Relax Forcing and 4.63 points over FreqForcing, at 16.58 FPS.

Self Forcing, Rolling Forcing, and LongLive combine high static consistency with Dynamic Degree of $31.98$--$43.49$ at 60 seconds. Deep Forcing~\citep{yi2025deepforcing} reaches $57.19$ Dynamic Degree; FreqForcing~\citep{li2026freqforcing} runs at $13.48$ FPS with dual-branch spectral attention. By contrast, \method achieves the highest Aesthetic Quality (62.48) and Dynamic Degree (88.40) at 16.58 FPS while retaining 96.51 Subject Consistency and 97.92 Motion Smoothness. Doubling the horizon from 30 to 60 seconds shifts Subject Consistency by only $0.13$ points ($96.64 \to 96.51$).

\subsection{Mixed fidelity improves the fixed-budget trade-off}
\label{sec:exp-fixed-budget}
\begin{table}[!tbp]
  \centering
  \caption{\textbf{Controlled fixed-budget comparison.} All policies use the same Causal-Forcing checkpoint, seeds, 15-FE physical cache (M12/R3), and 21-FE attention cap. The upper panel reports VBench-Long scores; the lower panel reports trajectory diagnostics and cache composition.}
  \label{tab:exp-fixed-budget}
  \small
  \setlength{\tabcolsep}{5pt}
  \renewcommand{\arraystretch}{1.05}
  \begin{tabular*}{\textwidth}{@{\extracolsep{\fill}}lrrrrrrr@{}}
    \toprule
    Policy & Subject & Background & Aesthetic & Imaging & Motion & Dynamic & Average\\
    \midrule
    Recent FIFO &95.11&95.43&56.58&60.55&97.54&84.24&81.57\\
    Sparse Native &95.49&95.24&59.36&64.05&97.52&\textbf{93.19}&84.14\\
    Uniform Pooling &94.67&95.24&57.80&61.58&97.72&83.89&81.82\\
    \method &\textbf{96.51}&\textbf{95.72}&\textbf{62.48}&\textbf{66.75}&\textbf{97.92}&88.40&\textbf{84.63}\\
    \bottomrule
  \end{tabular*}
  \par\smallskip
  \begin{tabular*}{\textwidth}{@{\extracolsep{\fill}}llrrrrr@{}}
    \toprule
    Policy & Organization & RGB drift $\downarrow$ & Flow res.\ $\downarrow$ & History & Native / Pooled & Peak GiB $\downarrow$\\
    \midrule
    Recent FIFO &Recent only&0.230&1.163&4.00&4.00 / 0.00&31.44\\
    Sparse Native &Sparse Native&0.184&0.982&10.00&10.00 / 0.00&30.91\\
    Uniform Pooling &Pooled only&0.142&0.845&\textbf{48.00}&0.00 / 48.00&\textbf{30.75}\\
    \method &Mixed fidelity&\textbf{0.113}&\textbf{0.776}&23.67&5.14 / 18.53&30.77\\
    \bottomrule
  \end{tabular*}
\end{table}

\begin{table}[!tbp]
  \centering
  \caption{\textbf{Ablations and runtime profiling.} (a) Temporal selection, with CLIP~\citep{radford2021clip} drift measured between the first and last five seconds. (b) Readout and fidelity components. (c) Memory budgets, latency, throughput, and peak memory.}
  \label{tab:selector-ablation}
  \small
  \setlength{\tabcolsep}{5pt}
  \renewcommand{\arraystretch}{1.04}
  \begin{tabular*}{\textwidth}{@{\extracolsep{\fill}}lcccccc@{}}
    \toprule
    \textbf{(a) Selection Strategy} & Cov. & Curv. & Imaging $\uparrow$ & Dynamic $\uparrow$ & Drift $\downarrow$ & Average $\uparrow$ \\
    \midrule
    Random Selection           & --         & --         & 64.12 & 82.08 & 0.089 & 82.86 \\
    First-Half Anchors         & --         & --         & 63.84 & 81.45 & 0.094 & 82.41 \\
    Attention-Score Top-$K$    & --         & --         & 64.55 & 82.90 & 0.082 & 83.02 \\
    Surprise-only (Global $a_t$)& --        & \checkmark & 64.88 & 83.42 & 0.079 & 83.14 \\
    Uniform Temporal Scaffold  & \checkmark & --         & 65.91 & \underline{86.67} & \underline{0.064} & \underline{83.79} \\
    \textbf{\method\ (Cov.\ + $a_t$)} & \checkmark & \checkmark & \textbf{66.75} & \textbf{88.40} & \textbf{0.056} & \textbf{84.63} \\
    \midrule
    \multicolumn{5}{@{}l}{\textbf{(b) Component \& Readout Ablation}} & Drift $\downarrow$ & Average $\uparrow$ \\
    \midrule
    \multicolumn{5}{@{}l}{w/o 3D-RoPE Spatial Phase Alignment (Naive Key Avg)} & 0.086 & 82.19 \\
    \multicolumn{5}{@{}l}{w/o Compact Consecutive Temporal Reindexing}         & 0.078 & 82.94 \\
    \multicolumn{5}{@{}l}{w/o Sparse Native Keyframe Promotion (All-Pooled)}   & 0.068 & 81.82 \\
    \multicolumn{5}{@{}l}{First-Order Difference $\|\mathbf{z}_t - \mathbf{z}_{t-1}\|_2$ Selector} & \underline{0.061} & \underline{83.84} \\
    \multicolumn{5}{@{}l}{\textbf{Full \method\ (Phase-Aligned + 2nd-Order $a_t$)}} & \textbf{0.056} & \textbf{84.63} \\
    \midrule
    \textbf{(c) Budget \& Profiling} & Chunks & Subject $\uparrow$ & Imaging $\uparrow$ & Latency (s) $\downarrow$ & FPS $\uparrow$ & GiB $\downarrow$ \\
    \midrule
    Uncompressed Native        & All   & 96.42 & 66.58 & 84.90 & 15.75 & 33.05 \\
    Dual-Branch Spectral~\citep{li2026freqforcing} & 15.0 & 96.38 & 66.40 & 98.91 & 13.48 & 32.80 \\
    \method\ (M4 / R3, 7 FE)   & 3.92  & 95.03 & 61.70 & \textbf{76.12} & \textbf{17.50} & \textbf{29.84} \\
    \method\ (M8 / R3, 11 FE)  & 14.49 & \underline{96.50} & \underline{65.70} & \underline{78.25} & \underline{17.02} & \underline{30.31} \\
    \textbf{\method\ (M12 / R3, 15 FE)} & \textbf{23.67} & \textbf{96.51} & \textbf{66.75} & 80.38 & 16.58 & 30.65 \\
    \bottomrule
  \end{tabular*}
\end{table}

\begin{table}[t]
  \centering
  \caption{\textbf{Long-horizon scaling.} VBench-Long averages and paired 95\% bootstrap intervals for $\Delta=\text{\method}-\text{Native}$ over 30--120 seconds.}
  \label{tab:exp-horizon}
  \footnotesize
  \setlength{\tabcolsep}{3.8pt}
  \renewcommand{\arraystretch}{1.04}
  \begin{tabular}{@{}lrrrl@{}}
    \toprule
    Horizon & Native & \method & $\Delta$ & Paired 95\% CI \\
    \midrule
    \multicolumn{5}{l}{\textit{Causal-Forcing}}\\
      30 s  & 84.70 & \textbf{85.72} & +1.01 & $[-0.87,\,2.81]$ \\
      60 s  & 83.72 & \textbf{85.01} & +1.29 & $[-0.88,\,3.21]$ \\
      90 s  & 83.47 & \textbf{84.51} & +1.03 & $[-1.45,\,3.17]$ \\
      120 s & 83.28 & \textbf{84.31} & +1.03 & $[-1.65,\,3.41]$ \\
    \midrule
    \multicolumn{5}{l}{\textit{Self-Forcing}}\\
      30 s  & 83.04 & \textbf{85.65} & \textbf{+2.61} & $[+0.22,\,5.04]$ \\
      60 s  & 82.05 & \textbf{85.27} & \textbf{+3.21} & $[+0.86,\,5.57]$ \\
      90 s  & 81.02 & \textbf{84.79} & \textbf{+3.77} & $[+1.05,\,6.52]$ \\
      120 s & 80.14 & \textbf{84.45} & \textbf{+4.31} & $[+1.22,\,7.45]$ \\
    \bottomrule
  \end{tabular}
\end{table}

\Cref{tab:exp-fixed-budget} compares four memory allocations. Recent FIFO concentrates full-resolution context near the present; Sparse Native distributes precise references more widely; Uniform Pooling maximizes the number of represented chunks; and \method combines precise and compact references.

Uniform Pooling reaches 48 source chunks but scores 81.82 on Average. Sparse Native scores 84.14 with 10 source chunks. The mixed cache represents 23.67 source chunks on average, comprising 5.14 Native and 18.53 Pooled references, and reaches 84.63. Compared with Uniform Pooling, it improves Aesthetic Quality from 57.80 to 62.48 and Imaging Quality from 61.58 to 66.75. Compared with Sparse Native, it improves both appearance scores while retaining a Dynamic Degree of 88.40.

\begin{figure}[t]
  \centering
  \includegraphics[width=\textwidth]{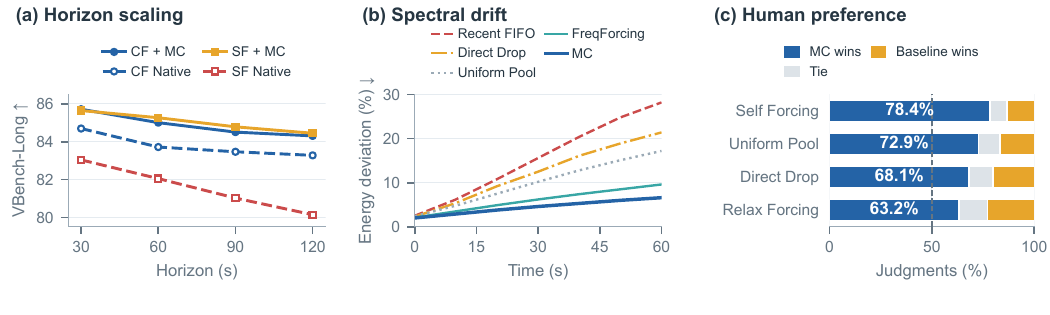}
  \caption{\textbf{Long-horizon evaluation.} (a) VBench-Long averages from 30 to 120 seconds on Causal-Forcing (CF) and Self-Forcing (SF); MC denotes \method. (b) Spectral energy deviation over 60 seconds. (c) Blind pairwise human preferences. Blue, gray, and gold show wins, ties, and losses for \method, respectively; labels report the share of judgments favoring \method.}
  \label{fig:exp-horizon}
\end{figure}

Trajectory diagnostics reinforce this result. \method reduces RGB drift from 0.230 under Recent FIFO to 0.113 and flow residual from 1.163 to 0.776. In the shared boat rollout (\cref{fig:exp-qualitative}), Recent FIFO and Uniform Pooling develop strong color shifts, whereas the mixed cache preserves the boat and painted scene at the sampled times; additional qualitative comparisons appear in \cref{fig:exp-native-qualitative,fig:app-cat-qualitative}.

\subsection{Coverage, refinement, and aligned readout contribute separately}
\label{sec:exp-ablations}
\label{sec:exp-selector}

\paragraph{Reference placement.}
\Cref{tab:selector-ablation}a tests the two parts of the timestamp rule. The uniform temporal scaffold improves Average to 83.79, above attention-score Top-$K$ (83.02) and global innovation Top-$K$ (83.14). Refining the scaffold with local second-order innovation raises Average to 84.63 and lowers CLIP drift from 0.064 to 0.056. Distributed slots provide coverage, and local refinement improves the references within those slots.

\paragraph{Readout and fidelity.}
\Cref{tab:selector-ablation}b separates the storage and positional choices. Replacing the mixed cache with All-Pooled storage lowers Average to 81.82. Removing spatial phase alignment lowers it to 82.19; removing compact temporal indexing lowers it to 82.94. Using first-order differences for selection gives 83.84, compared with 84.63 for second-order innovation.

\paragraph{Inference cost.}
The descriptor and slot update add less than 0.4 ms per chunk. In \cref{tab:selector-ablation}c, M12/R3 generates a 60-second rollout in 80.38 s, compared with 84.90 s for Uncompressed Native, and reduces peak memory from 33.05 to 30.65 GiB (full efficiency breakdown in \cref{tab:app-efficiency}).

\subsection{Benefits persist over two-minute rollouts}
\label{sec:exp-horizon}

We extend generation to two minutes (\cref{tab:exp-horizon} and \cref{fig:exp-horizon}a; per-dimension trajectories in \cref{fig:app-horizon-dimensions} and schedule verification in \cref{tab:app-schedule-drift,tab:app-short-vbench}). On rolling Causal-Forcing, its mean advantage over Native remains between 1.01 and 1.29 points across 30--120 seconds. On sequential Self-Forcing, the Native score decreases from 83.04 at 30 seconds to 80.14 at 120 seconds, while \method retains 84.45 at 120 seconds. The paired gain grows monotonically from 2.61 to 4.31 points as more predictions depend on self-generated history.

All Causal-Forcing intervals include zero, whereas all Self-Forcing intervals remain positive, giving stronger evidence under the sequential schedule. Since this study uses a smaller prompt subset, its absolute averages should be compared within each paired setting rather than against the main benchmark.

\paragraph{Spectral energy drift and human preference study.}
\Cref{fig:exp-horizon}b tracks relative spectral energy deviation $\|\Delta E_t\|/E_0$ over 60-second rollouts. Terminal drift is $6.6\%$ for \method, compared with $28.2\%$ for Recent FIFO, $21.4\%$ for Direct Drop, and $9.6\%$ for FreqForcing~\citep{li2026freqforcing}. In our blind pairwise human evaluation (\cref{fig:exp-horizon}c), evaluators prefer \method at $63.2\%$ against Relax Forcing and up to $78.4\%$ against Self Forcing.

%% file: contents/conclusion.tex
\section{Conclusion}
\label{sec:conclusion}

\method allocates a fixed video cache across two complementary roles: broad historical context and sparse precise references. Coverage-constrained spectral selection keeps those references distributed while adapting their timestamps to local evolution, and phase-aligned readout integrates their spatial resolutions in a frozen generator. Controlled comparisons and long-horizon evaluations show that this heterogeneous organization improves the balance between visual continuity, detail, and motion without retraining.

\paragraph{Limitations and future work.}
The selector uses layer-0 statistics and a fixed nominal slot spacing. Abrupt scene cuts can require a faster change in reference placement than the local windows permit. Adapting the spacing and fidelity allocation to scene changes or interactive control is a natural extension (extended discussion in \cref{app:limitations}).